%% file: main.tex
\documentclass[11pt,a4paper]{article}
\usepackage[margin=26mm,footskip=12mm]{geometry}
\usepackage[T1]{fontenc}
\usepackage{newtxtext}
\usepackage{amsmath}
\usepackage{newtxmath}
\usepackage{microtype}
\usepackage{graphicx}
\usepackage{booktabs,array,longtable}
\usepackage{caption}
\usepackage{titlesec,placeins}
\usepackage[numbers,sort&compress]{natbib}
\usepackage{xcolor}
\usepackage{xurl}
\definecolor{linkblue}{HTML}{174E75}
\usepackage[colorlinks=true,allcolors=linkblue,bookmarksnumbered=true]{hyperref}
\usepackage{bookmark}

\hypersetup{
  pdfauthor={Shichen Zhou, Runxiang Wang, Kai Li, Chunkai Li, Ke Li, Beijiang Liu, Yifan Zhang, Jian Cheng},
  pdflang={en}
}
\newcommand{\doi}[1]{\href{https://doi.org/#1}{doi:\,\nolinkurl{#1}}}
\titleformat{\section}{\Large\bfseries}{\thesection}{0.55em}{}
\titleformat{\subsection}{\large\bfseries}{\thesubsection}{0.55em}{}
\titlespacing*{\section}{0pt}{2.3ex plus 0.6ex}{1ex}
\titlespacing*{\subsection}{0pt}{2.0ex plus 0.5ex}{0.7ex}
\makeatletter
\renewcommand{\@maketitle}{
  \hypersetup{pdftitle={\@title}}
  \begin{center}
    \parbox{1\linewidth}{\centering\fontsize{19}{22}\selectfont\bfseries \@title\par}\par
    \vspace{0.95em}
    {\large \@author\par}
  \end{center}
}
\makeatother

\title{ARTS: Autoregressive Reconstruction of Hidden Trees in Particle Physics and Beyond}
\author{
  Shichen Zhou\textsuperscript{1,2}, Runxiang Wang\textsuperscript{1,2},
  Kai Li\textsuperscript{2}, Chunkai Li\textsuperscript{3},\\[2pt]
  Ke Li\textsuperscript{3}, Beijiang Liu\textsuperscript{3},
  Yifan Zhang\textsuperscript{1,2,*}, Jian Cheng\textsuperscript{1,2}\\[7pt]
  \small
  \textsuperscript{1}School of Advanced Interdisciplinary Sciences,
  University of Chinese Academy of Sciences, Beijing, China\\
  \textsuperscript{2}Institute of Automation, Chinese Academy of Sciences, Beijing, China\\
  \textsuperscript{3}Institute of High Energy Physics, Chinese Academy of Sciences, Beijing, China\\[3pt]
  \textsuperscript{*}Correspondence to \href{mailto:yfzhang@nlpr.ia.ac.cn}{\texttt{yfzhang@nlpr.ia.ac.cn}}
}
\date{}

\begin{document}
\maketitle

\begin{abstract}
\noindent
Inferring latent tree structure from noisy, variable-size observations is a central
challenge across the sciences: a collider event is seen only through the stable particles
that survive a decay cascade, and a tissue's division history only through heritable
barcode edits in sampled cells. Prevailing learning approaches predict pairwise ancestral
relations, requiring $O(N^2)$ independently classified labels that need not assemble into
a valid tree, as well as explicit handling of non-participating inputs when background
candidates are present. Here we show that trees can instead be generated directly. ARTS
(Autoregressive Reconstruction of Tree Structures) encodes a topology as a sequence of
input indices and nested parentheses whose length is linear in the number of participating
leaves. Generating the indices and their grouping together lets ARTS select candidates and
reconstruct the tree without explicit background labels. Many sequences encode the same
tree. Ablations show that grounding index tokens to individual inputs is critical and that
resampling equivalent serializations during training improves reconstruction. Our sample
of 1.3 million simulated events from the Beijing Spectrometer III (BESIII) experiment
spans 200 decay-tree categories. ARTS reconstructs 55.8\% of the 130,082 held-out test
events exactly, roughly doubling the accuracy of two pairwise baselines. The margin widens
as trees grow. After replacing the input encoder and retraining on simulated cell
lineages, ARTS achieves triplet accuracy comparable to that of Startle and LAML, with
approximately 9-fold and 466-fold speedups, respectively, under the reported inference
settings. These results support autoregressive generation as a general approach to
reconstructing hidden trees from their leaves.
\end{abstract}

\section{Introduction}\label{sec:introduction}
Across the sciences, the structure of interest is often a tree that no
instrument records directly. Evolutionary relationships must be inferred from present-day
genomes~\cite{bibPhylogeny}; the division history of a tissue from heritable barcode edits
in sampled cells~\cite{bibCassiopeia}; and the decay cascade of short-lived particles
produced in a collider event from the final-state particles recorded by the
detector~\cite{bib32}. Despite their different underlying processes, each task recovers a
latent rooted hierarchy from information attached only to its leaves, and in each the space
of candidate trees grows combinatorially with the number of leaves. In some settings, the
observations may also include objects that do not belong to the tree at all. These shared
properties make latent-tree reconstruction a natural testbed for the question of how
learning systems should represent and produce discrete, variable-size structured outputs.

Particle physics offers an unusually demanding instance. In a collision
event, unstable particles decay through intermediate states into final-state
particles recorded by the detector. Recovering the full decay tree underpins
rare-decay searches, background suppression and precision
measurements~\cite{bib10,bib11}. The Beijing Spectrometer III (BESIII), an
experiment at the BEPCII electron--positron collider in Beijing, illustrates
the difficulty~\cite{bib1,bib2,bib3,bib4,bib5}. Its large samples of
charmonium states, such as the \(\eta_c\) studied here, decay into hundreds
of hadronic final states, and each event may contain many reconstructed
candidates, including alternative particle-identification hypotheses for the
same track and spurious photons. Conventional pipelines build intermediate
candidates stage by stage under mode-specific hypotheses, using vertex
constraints, mass windows and kinematic fits~\cite{bib6,bib7,bib8}; the
Full Event Interpretation algorithm at Belle~II learns stage-wise candidate
scores but retains the hypothesis-driven reconstruction
cascade~\cite{bib9}. Deep-learning approaches to decay reconstruction,
including SPA-NET~\cite{bib27,bib28,bib29}, Topograph~\cite{bib30} and
hypergraph-based models~\cite{bib31}, likewise assume a predefined target
structure and learn assignments within it.

For methods that treat the tree structure itself as the prediction target, a common strategy
is to decompose the hierarchy into pairwise relations. In particle-decay reconstruction,
Kahn et al.~\cite{bib32} introduced the
lowest-common-ancestor generation (LCAG) matrix to encode pairwise ancestral
labels among final-state particles and used a graph-based model to predict
these labels. PASCL extends this formulation with graph-structured perturbations and
supervised contrastive learning~\cite{bib33}, while Deep Full Event Interpretation extends
LCA-based reconstruction to
high-multiplicity hadron-collider settings~\cite{bib34}.  A similar pairwise strategy
appears in supervised cell-lineage reconstruction: AMbeRland-TR predicts cell-pair
relationships at successive tree levels~\cite{bibAMbeRland}. Other approaches formulate
lineage reconstruction as an instance-specific tree optimization problem, searching tree
space under parsimony or likelihood objectives~\cite{bibCassiopeia,bibStartle,bibLAML}.
Pairwise formulations share three limitations. First, their output grows as
\(O(N^2)\) with the number of input objects, although a tree with \(n\)
leaves admits an \(O(n)\)-length structural representation. Second, pairwise relations are
classified separately and therefore need not assemble into a consistent tree. Third,
deciding which inputs participate in the target tree requires explicit treatment of input
selection.

Here we ask whether a model can instead write the tree down. We introduce ARTS
(Autoregressive Reconstruction of Tree Structures), a framework that represents tree
topology as a symbolic sequence of input-object indices and nested parentheses and generates
it autoregressively from the observed inputs. For a tree with \(n\) participating leaves,
the sequence length is at most \(3n-2\). Because only participating inputs appear in the
sequence, object selection and hierarchical organization are expressed in the same output.
Two learning issues arise from this index-based representation: index tokens must be
grounded to specific inputs, and the same unordered tree admits multiple equivalent
serializations. We address them with positional identity embeddings and equivalent-sequence
resampling, and quantify their roles by ablation.

We first evaluate ARTS on two particle-decay benchmarks. On a synthetic
benchmark, it outperforms two LCAG-based baselines in exact topology
reconstruction, with larger gains as the leaf-count threshold increases, and retains its advantage across an eightfold range of
training-set sizes. We then evaluate ARTS using a fully simulated BESIII
dataset containing 1.3 million events across 200 decay-tree categories,
where the inputs are detector-level candidates including alternative
particle hypotheses and background candidates. ARTS achieves 55.8\% exact topology accuracy
on held-out test events, roughly twice that of the two baselines. To assess the reliability
of reconstructed decay trees, we develop a lightweight event-level confidence estimator that
estimates the probability that a reconstructed tree is completely correct. Confidence-guided
event selection achieves a favorable purity--absolute-efficiency trade-off, allowing ARTS to
retain substantially more correctly reconstructed events than the baselines at matched
purity over a broad operating range. We further adapt ARTS to simulated cell-lineage
reconstruction by modifying the input encoder while retaining the same topology
representation and autoregressive framework. After training on lineage data, ARTS achieves
reconstruction quality comparable to established parsimony and likelihood methods, with
reconstruction time reduced by roughly one to three orders of magnitude. These results
support autoregressive topology generation as a general formulation for learning hidden
trees from leaf-level observations.

\section{Results}\label{sec4}

\subsection{Tree reconstruction as constrained sequence generation}\label{subsec:arts_overview}

\begin{figure}[!htbp]
    \centering
    \includegraphics[
        width=\textwidth,
        trim=5bp 112bp 21bp 70bp,
        clip
    ]{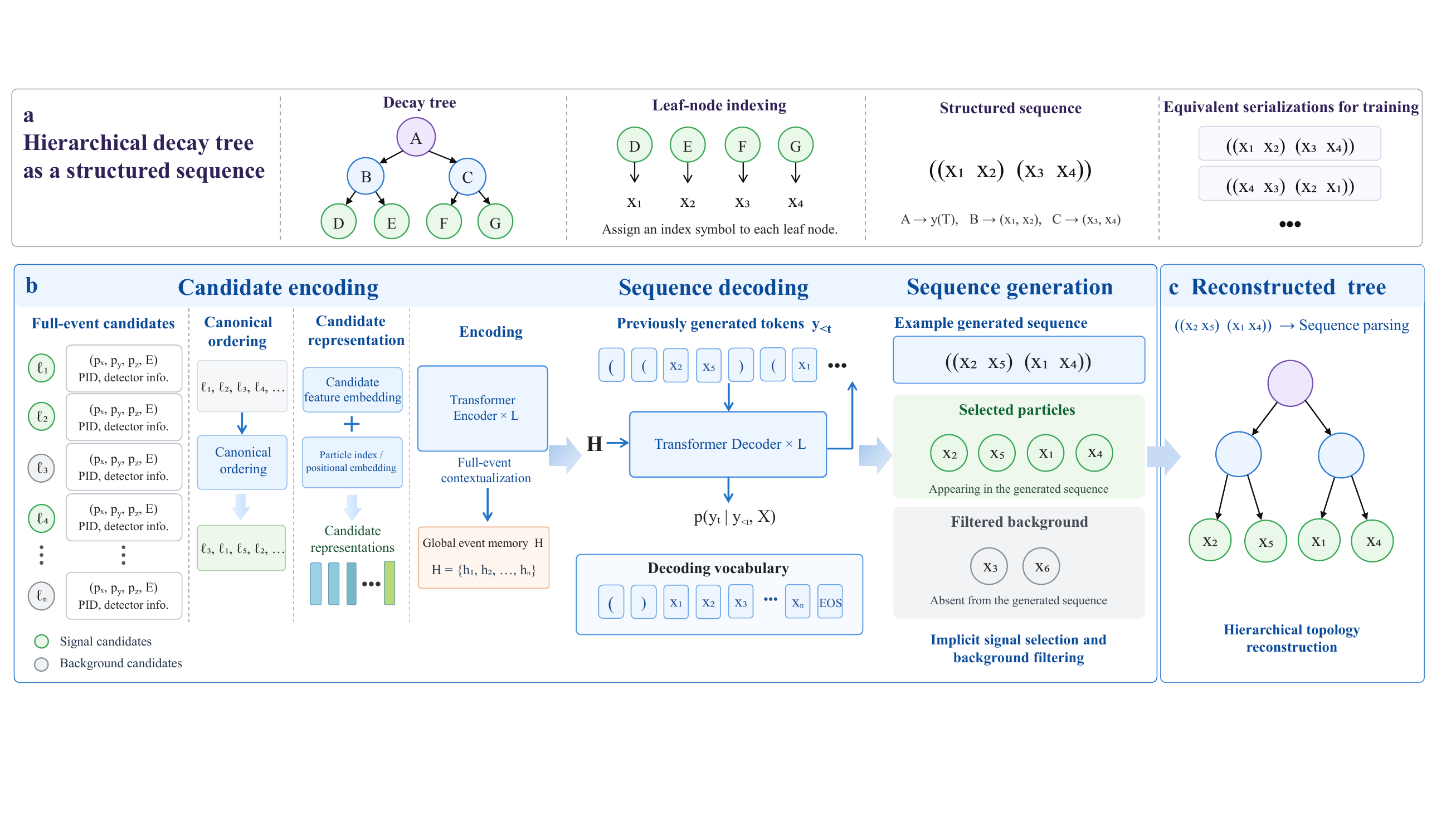}
    \caption{
    \textbf{The ARTS framework for particle-decay reconstruction.}
    \textbf{a}, Tree-to-sequence representation. In this
    illustration, leaves D--G correspond to input indices
    \(x_1,\ldots,x_4\), while A--C denote internal nodes.
    Nested parentheses encode the tree hierarchy, yielding
    \(((x_1\,x_2)\,(x_3\,x_4))\). Permuting sibling subtrees
    produces equivalent serializations of the same tree, such
    as \(((x_4\,x_3)\,(x_2\,x_1))\), which are resampled
    as training targets.
    \textbf{b}, Autoregressive reconstruction. Reconstructed
    particle candidates, including alternative particle
    hypotheses and background candidates, are arranged in
    a deterministic mass-based order and embedded using
    their observed features. Positional embeddings associate
    input positions with their corresponding index tokens.
    A Transformer encoder produces contextual representations
    \(H\), and a Transformer decoder autoregressively generates
    the topology sequence conditioned on \(H\) and previously
    generated tokens. Decoding constraints prevent out-of-range
    and repeated index tokens.
    \textbf{c}, Reconstructed output. The generated sequence
    \(((x_2\,x_5)\,(x_1\,x_4))\) is parsed into a tree.
    Indices appearing in the sequence identify selected
    candidates, while \(x_3\) and \(x_6\) are omitted in this
    example. Candidate selection and hierarchical reconstruction
    are thus expressed within the same generated output.
}
    \label{fig:method_overview}
\end{figure}

ARTS reconstructs a latent rooted tree from a set of observed objects by
writing the tree down as a sequence (Fig.~\ref{fig:method_overview}).
Each input object is assigned an index token, and a pair of parentheses
delimits the children of an internal node. For example, for four inputs, the sequence
\(((x_1\,x_3)\,x_4)\) selects \(x_1\), \(x_3\) and \(x_4\): the first two
form a subtree, which joins \(x_4\) at the next level, whereas \(x_2\) is
absent and therefore does not participate in the reconstructed tree.
Object selection and hierarchical organization are thus expressed in the
same output. Nested parentheses explicitly encode the tree hierarchy. Each
participating leaf contributes one index and each internal node
one pair of parentheses, so the sequence length grows linearly
with the number of participating leaves, rather than quadratically
with the number of inputs as in a pairwise ancestry matrix.

An encoder maps the observed features to contextual representations of the
input objects, and a Transformer decoder autoregressively predicts the
topology sequence conditioned on these representations and the preceding
tokens. Two properties of the representation shape training. First, each generated index
token must be associated with a specific input object, and positional embeddings provide the
identity information needed for this correspondence. For particle-decay inputs, we
additionally apply a deterministic mass-based ordering to reduce variation from arbitrary
input permutations. Second, because sibling subtrees are unordered, one topology admits many
equivalent serializations; rather than fixing a canonical one, we resample targets during
training by independently permuting the child subtrees of internal nodes. At inference, ARTS
generates sequences by beam
search under two index-level constraints, a range constraint that masks
tokens \(x_i\) with \(i>N\) and a uniqueness constraint that prevents any
index from appearing twice, and parses the nested groups to recover the
tree. Task-specific input modules encode truth-level particle momenta,
detector-level candidate features and cell barcode states (Methods).
The topology representation, autoregressive objective, resampling
and decoding constraints are retained across tasks.

\subsection{The advantage of generation over pairwise labelling grows with tree size}\label{subsec:synthetic}

We first compared ARTS with the LCAG-based methods BaumBauen and PASCL on the public
synthetic decay benchmark of Kahn et al.~\cite{bib32,bib33}, in which each event is
represented by the truth-level four-momenta of its final-state particles. The benchmark
comprises 200
decay topologies with up to 16 leaves; in the default setting we sample
2,000 training, 2,000 validation and 2,000 test events per topology, and
report the cumulative exact-topology accuracy \(\mathrm{Acc}_{\mathrm{LCAG}}\)
defined by Kahn et al.~\cite{bib32} for test events with no more than a given number of
leaves (Methods).

\begin{table}[!htbp]
\caption{
Cumulative exact topology reconstruction accuracy on the particle-decay benchmarks.
The upper block reports the synthetic benchmark by leaf-count threshold; the lower block
reports BESIII simulation by reconstructed-candidate-count threshold.
Values are $\mathrm{Acc}_{\mathrm{LCAG}}$ (\%) for events with no more than the indicated number of inputs.
All denotes the full BESIII test set. Bold values mark the best result among the three full
models at each threshold. The separate ablation rows w/o PE, w/o CO and w/o RS remove
positional encoding, canonical ordering and equivalent-sequence resampling, respectively.
In w/o RS, each event uses a fixed target serialization while the numbers of target
presentations and optimization updates remain unchanged.
}
\label{tab:main_performance}

\centering
\small
\setlength{\tabcolsep}{1.1pt}
\renewcommand{\arraystretch}{1.12}

\begin{tabular*}{\linewidth}{@{}l@{\extracolsep{\fill}}*{15}{c}@{}}
\toprule
\multicolumn{16}{c}{
Synthetic benchmark: average $\mathrm{Acc}_{\mathrm{LCAG}}$ (\%) for leaves up to and including
} \\
\midrule

Model
& 2 & 3 & 4 & 5 & 6 & 7 & 8 & 9
& 10 & 11 & 12 & 13 & 14 & 15 & 16 \\
\midrule

BaumBauen & \textbf{100.00} & 99.27 & 99.02 & 98.67 & 96.84 & 93.37 & 90.02 & 83.09 & 75.32 & 70.40 & 66.01 & 64.17 & 63.32 & 62.76 & 61.51 \\
PASCL & \textbf{100.00} & 99.07 & 98.80 & 98.37 & 96.36 & 93.08 & 91.14 & 85.87 & 78.89 & 74.79 & 70.09 & 68.14 & 67.28 & 66.67 & 65.34 \\
ARTS & \textbf{100.00} & \textbf{99.34} & \textbf{99.22} & \textbf{99.23} & \textbf{98.37} & \textbf{96.65} & \textbf{95.77} & \textbf{93.42} & \textbf{89.93} & \textbf{87.60} & \textbf{84.70} & \textbf{83.32} & \textbf{82.53} & \textbf{81.95} & \textbf{80.45} \\
\midrule
w/o PE & 100.00 & 77.11 & 59.74 & 46.26 & 38.68 & 27.69 & 21.35 & 16.13 & 12.87 & 11.37 & 10.45 & 10.13 & 9.97 & 9.87 & 9.67 \\
w/o CO & 100.00 & 99.07 & 99.02 & 98.98 & 98.06 & 96.28 & 95.25 & 92.62 & 88.54 & 86.00 & 82.83 & 81.33 & 80.51 & 79.92 & 78.41 \\
w/o RS & 100.00 & 99.44 & 99.29 & 99.24 & 98.23 & 96.24 & 94.99 & 91.79 & 86.13 & 82.78 & 78.84 & 77.03 & 76.14 & 75.52 & 74.06 \\

\bottomrule
\end{tabular*}

\par\vspace{0.75em}

\begin{tabular*}{\linewidth}{@{}l@{\extracolsep{\fill}}*{12}{c}@{}}
\toprule
\multicolumn{13}{c}{
BESIII simulation: average $\mathrm{Acc}_{\mathrm{LCAG}}$ (\%) for candidates up to and including
} \\
\midrule

Model
& 5 & 6 & 7 & 8 & 9 & 10 & 11
& 12 & 13 & 14 & 15 & All \\
\midrule

BaumBauen
& \textbf{98.88} & 92.52 & 62.96 & 52.60 & 42.69 & 37.09 & 32.34 & 29.22 & 27.30 & 26.28 & 25.77 & 25.31 \\

PASCL
& \textbf{98.88} & 93.07 & 62.74 & 51.78 & 43.48 & 38.61 & 34.20  & 31.19 & 29.25 & 28.18 & 27.64 & 27.15 \\

ARTS
& \textbf{98.88} & \textbf{96.68} & \textbf{83.71} & \textbf{76.76} & \textbf{72.77} & \textbf{68.87} & \textbf{64.05} & \textbf{60.76} & \textbf{58.70} & \textbf{57.46} & \textbf{56.67} & \textbf{55.81} \\

\bottomrule
\end{tabular*}

\end{table}

On the full test set, ARTS reconstructs 80.45\% of decay trees exactly,
compared with 61.51\% for BaumBauen and 65.34\% for PASCL
(Table~\ref{tab:main_performance}, upper block). All three methods achieve high accuracy for
events with up to six leaves (all above 96\%), with only modest differences. As larger trees
are included, the performance gap widens: from the six-leaf threshold to the full test set,
accuracy decreases by 17.92 percentage points for ARTS, compared with 35.33 and 31.02 points
for BaumBauen and PASCL, respectively.

\begin{figure}[!htbp]
    \centering
    \includegraphics[width=0.96\textwidth]{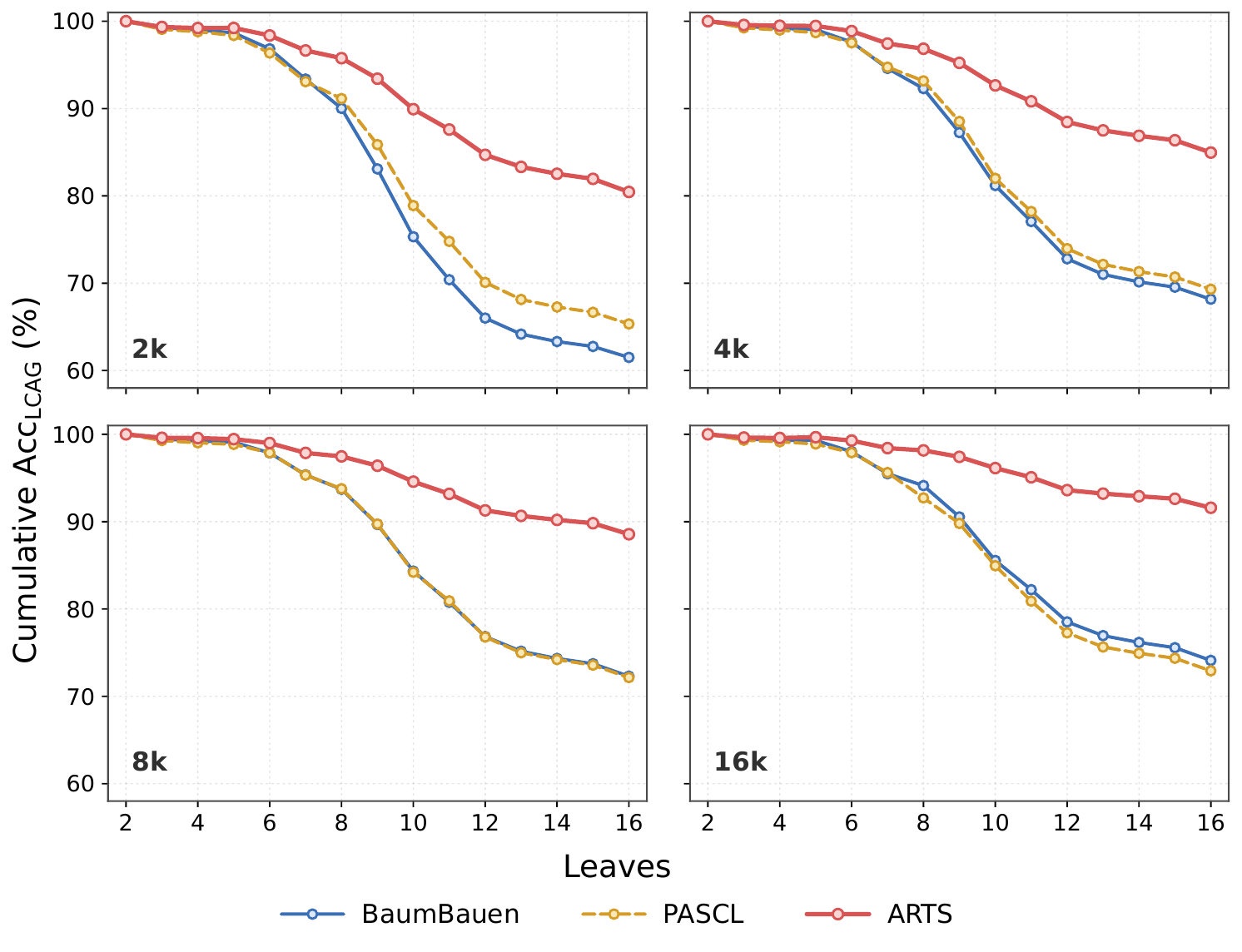}

    \caption{
    Reconstruction performance across training-set sizes on the synthetic particle-decay benchmark.
    Cumulative $\mathrm{Acc}_{\mathrm{LCAG}}$ (\%) is reported for test events with no more
    than the indicated number of leaves. The four plots use 2,000, 4,000, 8,000 and 16,000
    training events per topology, from left to right and top to bottom. All settings use the
    same 200 topologies and fixed validation and test sets.
    }
    \label{fig:synthetic_results}
\end{figure}

The advantage persists across an eightfold range of training data. Holding
the 200 topologies and the validation and test sets fixed, we increased the
training events per topology from 2,000 to 16,000
(Fig.~\ref{fig:synthetic_results}). Accuracy rises
from 80.45\% to 91.59\% for ARTS, from 61.51\% to 74.11\% for BaumBauen and
from 65.34\% to 72.92\% for PASCL. ARTS trained on 2,000 events per topology
remains more accurate than either baseline trained on 16,000. The final doubling
from 8,000 to 16,000 events per topology adds 3.03 percentage points for ARTS,
compared with 1.81 for BaumBauen and 0.77 for
PASCL. PASCL's early advantage over BaumBauen narrows with scale, which may
reflect its perturbation setting having been tuned at the smallest training
size and held fixed thereafter (Methods).

\subsection{Index grounding and serialization ambiguity govern learning}\label{subsec:ablation}

Ablations under the default benchmark configuration isolate what the
sequence formulation requires (Table~\ref{tab:main_performance}, ablation
rows). We removed positional embeddings from the input representation
(w/o~PE), replaced the mass-based ordering with random within-event
permutations while retaining positional embeddings (w/o~CO), and disabled
equivalent-sequence resampling while keeping the number of target
presentations and optimization updates unchanged, so that each event was
always supervised by the same serialization (w/o~RS).

Removing positional embeddings reduces full-test-set accuracy from 80.45\% to
9.67\%. Even for events with up to three leaves, accuracy falls from 99.34\%
to 77.11\%. Because
the output vocabulary refers explicitly to input indices, each generated index
token must be tied to a particular input; particle features and input
ordering alone do not establish this correspondence, and an explicit
positional identity is required to ground symbolic outputs in continuous
inputs. By contrast, replacing mass-based ordering with random input permutations
reduces accuracy by only 2.04 percentage points (to 78.41\%). Although the
input particles have no intrinsic order, positional embeddings introduce
dependence on their assigned positions. Canonical ordering reduces
variation from arbitrary input permutations by providing a consistent
input arrangement.

Disabling resampling lowers full-test-set accuracy from 80.45\% to 74.06\%.
The loss is negligible for small trees (98.23\% versus 98.37\% at up to six
leaves) and grows with tree size, where the number of equivalent
serializations grows combinatorially. Because the training budget is
matched, the gain reflects exposure to the equivalence class of a tree
rather than additional training. Together, the ablations show that positional identity is critical for
input-index grounding in ARTS, while training with multiple equivalent
serializations improves reconstruction over supervision with a single
fixed serialization.

\begin{figure}[!htbp]
    \centering
    \includegraphics[width=0.92\textwidth]{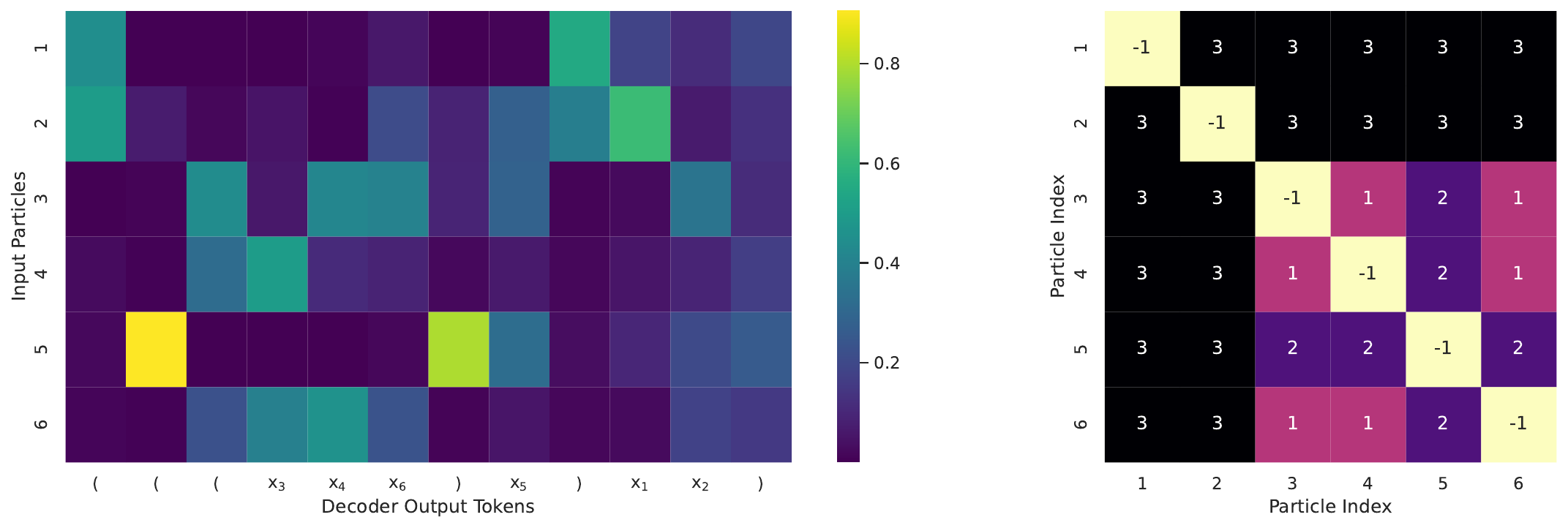}
    \caption{
    Decoder cross-attention and reference topology for a representative synthetic event.
    The left panel shows attention weights between output topology tokens (horizontal axis)
    and input particles (vertical axis) in the fifth decoder layer. The right panel shows
    the corresponding LCAG matrix.
    }
    \label{fig:attention}
\end{figure}

Decoder cross-attention is consistent with the model having internalized
this nesting (Fig.~\ref{fig:attention}). In the penultimate decoder layer,
which shows the clearest regularities across events, index tokens that
share a parent attend to the same group of inputs; for the subsequence
\((x_3\,x_4\,x_6)\) of the event shown, the opening parenthesis attends to
the members of the group about to be opened, and the matching closing
parenthesis shifts attention to \(x_5\), the sibling branch at the next
level. The pattern resembles a stack discipline, in which an opening
parenthesis initiates a group, index tokens populate it and a closing
parenthesis returns generation to the enclosing level, although we make no claim that the
decoder implements an explicit stack.

\subsection{Joint candidate selection and reconstruction in simulated BESIII events}\label{subsec:besiii}

We next evaluated ARTS at detector level on fully simulated BESIII events
covering the 200 most frequent complete \(\eta_c\) decay trees, using
reconstructed candidates as inputs. Each event contains signal candidates
matched to the truth-level final-state particles of the target decay,
additional particle-identification hypotheses for the same charged tracks,
treated as distinct candidates, and unmatched neutral candidates (Methods;
Table~\ref{tab:besiii_inputs}). The task therefore couples selection and structure:
a method must decide which candidates belong to the decay and how they are
organized. ARTS expresses both in one sequence, in which only participating
candidates appear. For the LCAG baselines, which require a label for every
candidate pair, we extended the target matrix with a non-participating
class for any pair involving a background candidate and replaced their
input-embedding modules with the candidate-feature encoder used by ARTS,
retaining their NRI-based backbones (Methods).

\begin{table}[!htbp]
\caption{
Candidate selection and topology reconstruction across BESIII decay modes.
Results are shown for the ten most frequent $\eta_c$ decay modes in the test set.
$\mathrm{Acc}_{\mathrm{LCAG}}$ and $\mathrm{Acc}_{\mathrm{sel}}$ report exact topology and
exact selection accuracy, respectively; $\mathrm{Rec}$ and $\mathrm{Rej}$ report
signal-candidate recall and background-candidate rejection as defined in Methods. All values
are percentages. The Overall row includes all test events, not only the ten listed modes.
}
\label{tab:decay_modes}
\centering
\small
\setlength{\tabcolsep}{3pt}
\renewcommand{\arraystretch}{1.15}

\begin{tabular*}{\textwidth}{@{}l@{\extracolsep{\fill}}cccc@{}}
\toprule
Decay mode
& $\mathrm{Acc}_{\mathrm{LCAG}}$ (\%)
& $\mathrm{Acc}_{\mathrm{sel}}$ (\%)
& $\mathrm{Rec}$ (\%)
& $\mathrm{Rej}$ (\%) \\
\midrule
$\eta_c \to \pi^0\pi^+\pi^+\pi^-\pi^-$
& 51.61 & 83.38 & 98.76 & 88.43 \\

$\eta_c \to \pi^0\pi^0\pi^+\pi^-$
& 65.66 & 90.09 & 99.05 & 90.34 \\

$\eta_c \to \pi^0\pi^+\pi^-K^+K^-$
& 53.61 & 88.45 & 98.61 & 91.65 \\

$\eta_c \to \pi^+\pi^+\pi^+\pi^-\pi^-\pi^-$
& 90.89 & 92.39 & 99.13 & 96.36 \\

$\eta_c \to \pi^+\pi^+\pi^-\pi^-$
& 77.69 & 93.57 & 99.04 & 95.98 \\

$\eta_c \to \pi^0K^+K^-$
& 81.72 & 92.67 & 98.92 & 90.81 \\

$\eta_c \to \pi^+\pi^-K^+K^-$
& 59.98 & 93.15 & 98.98 & 95.03 \\

$\eta_c \to \pi^0p\bar{p}$
& 67.78 & 80.47 & 96.90 & 91.97 \\

$\eta_c \to \pi^-\bar{K}^{0}K^+,\ \bar{K}^{0}\to K_S^0,\ K_S^0\to\pi^+\pi^-$
& 91.13 & 93.61 & 99.06 & 94.69 \\

$\eta_c \to \pi^+K^{0}K^-,\ K^{0}\to K_S^0,\ K_S^0\to\pi^+\pi^-$
& 90.83 & 93.06 & 98.97 & 95.08 \\
\midrule
Overall
& 55.81 & 85.76 & 98.17 & 90.93 \\
\bottomrule
\end{tabular*}
\end{table}

ARTS reconstructs the complete decay tree exactly in 55.81\% of test events, compared with
25.31\% for BaumBauen and 27.15\% for PASCL (Table~\ref{tab:main_performance}, lower block).
All three methods achieved 98.88\% accuracy for events with up to five candidates, but
ARTS's advantage widened as the candidate-count threshold increased, exceeding 20 percentage
points at the seven-candidate threshold and reaching approximately 30 points at thresholds
of nine candidates and above.

We next examine ARTS's candidate-selection performance and its relationship to topology
reconstruction (Table~\ref{tab:decay_modes}). ARTS identifies the exact signal-candidate set
in 85.76\% of test events, 29.95 percentage points higher than its exact-topology accuracy.
On events containing background candidates, event-averaged signal-candidate recall and
background rejection are 98.17\% and 90.93\%, respectively.

Among the ten modes in Table~\ref{tab:decay_modes}, those with all-charged final
states generally achieve higher exact-topology accuracy than those involving \(\pi^0\)
mesons. This trend may partly reflect the poorer kinematic resolution of neutral candidates
reconstructed from calorimeter measurements compared with charged tracks, making complete
decay-tree reconstruction more challenging.

\subsection{Confidence-guided selection of reconstructed decay trees}\label{subsec:confidence_results}

Previous decay-reconstruction studies have used selection thresholds to balance efficiency
and sample purity~\cite{bib9,GFEI}.
We examine this trade-off for complete decay trees reconstructed by ARTS
and the LCAG-based baselines on simulated BESIII events. For ARTS, the
native sequence score describes a particular serialization, whereas the
same unordered topology admits multiple equivalent serializations.
We therefore construct a reconstruction-specific confidence estimator that
combines generation confidence, serialization multiplicity and input-candidate
count. Its learned score \(q\) estimates the reliability of each complete
reconstruction (Methods).

\begin{figure}[!htbp]
    \centering
    \includegraphics[width=0.82\textwidth]{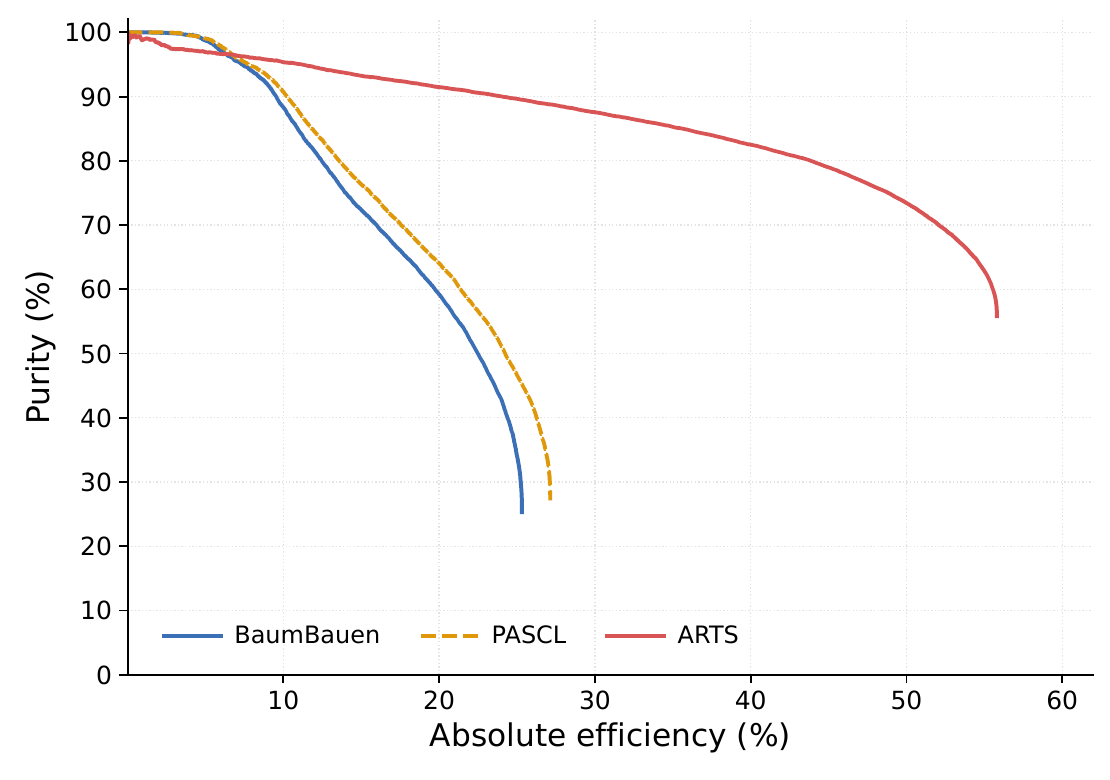}
    \caption{
    Confidence-guided selection of reconstructed decay trees in simulated BESIII events.
    Curves use the same 130,082 test events. ARTS predictions are ranked by the learned
    whole-tree correctness score \(q\) (Methods); BaumBauen and PASCL predictions are ranked
    by their native geometric-mean LCAG confidence. Purity is the fraction of accepted
    events with completely correct candidate identities and tree hierarchy. Absolute
    efficiency is the number of accepted, correctly reconstructed events divided by all test
    events. Reconstruction outputs remain fixed; invalid predictions count as incorrect, and
    events with equal scores are accepted together.
    }
    \label{fig:efficiency_purity}
\end{figure}

In Fig.~\ref{fig:efficiency_purity}, ARTS uses the learned confidence score \(q\), whereas
BaumBauen and PASCL use the geometric mean of their predicted LCAG-class probabilities. The
curves show that ARTS achieves a more favorable purity--absolute-efficiency trade-off over
most of the evaluated range. As the confidence threshold is relaxed and more events are
accepted, the purity of the two baselines decreases relatively rapidly, while ARTS maintains
comparatively high purity and retains substantially more correctly reconstructed events. At
target purities of 80\% and 90\%, the maximum absolute efficiencies of ARTS are 43.87\% and
24.05\%, respectively. This advantage reflects both its higher intrinsic reconstruction
accuracy and the effectiveness of confidence-guided selection. At
the most stringent confidence thresholds, however, the baselines achieve slightly higher
purities when only a small fraction of events is retained. This may partly reflect
high-confidence errors in autoregressive topology generation, where subsequent tokens can
still receive high conditional probabilities after an incorrect earlier grouping decision,
making some incorrectly reconstructed trees difficult to identify from generation confidence
alone.

\subsection{The formulation transfers to cell-lineage reconstruction}\label{subsec:lineage}
To test whether the formulation depends on anything specific to particle
physics, we applied ARTS to cell-lineage reconstruction, in which the
division history of sampled cells is inferred from heritable barcode edits.
We replaced only the input encoder with a module that embeds per-cell
barcode states and pairwise mutation relations (Section~\ref{subsec2.2}).
The topology representation,
autoregressive objective, resampling and decoding constraints were
unchanged. On lineages simulated with Cassiopeia (Methods), we compared
ARTS with the greedy parsimony solver Cassiopeia-Greedy~\cite{bibCassiopeia},
the parsimony method Startle~\cite{bibStartle}, the maximum-likelihood
method LAML~\cite{bibLAML} and AMbeRland-XGB, an XGBoost-based adaptation
of the supervised, level-wise pairwise method AMbeRland-TR~\cite{bibAMbeRland}.
ARTS and AMbeRland-XGB were trained on 500,000 simulated lineages and
validated on 2,000 further lineages. The remaining methods reconstruct each test lineage independently
using their respective inference procedures. All methods were evaluated on the same 2,000 held-out lineages
(Table~\ref{tab:cell_lineage_results}).

\begin{table}[!htbp]
\caption{
Cell-lineage reconstruction quality and reconstruction time on 2,000 test
lineages. Triplet accuracy and normalized RF distance are averaged over the
test set. Reconstruction time excludes data and model loading, metric computation
and output writing; per-lineage times are amortized over the full test set. AMbeRland-XGB
denotes our XGBoost-based adaptation of
AMbeRland-TR, in which the original \texttt{gbm} learner is replaced while
retaining its hierarchical pairwise reconstruction framework. Bold marks the
best mean reconstruction quality.
}
\label{tab:cell_lineage_results}
\centering
\small
\setlength{\tabcolsep}{5pt}
\renewcommand{\arraystretch}{1.16}

\begin{tabular*}{\linewidth}{@{}l@{\extracolsep{\fill}}cccc@{}}
\toprule
Method
& Triplet $\uparrow$
& Norm.\ RF $\downarrow$
& \shortstack{Reconstruction\\time (s)}
& \shortstack{Time per\\lineage (s)} \\
\midrule

Cassiopeia-Greedy
& 0.7331 & 0.5405 & 57.8 & 0.0289 \\

Startle
& 0.8457 & 0.4334 & 2,215.1 & 1.1076 \\

LAML
& 0.8460 & 0.4161 & 116,754.2 & 58.3771 \\

AMbeRland-XGB
& 0.7496 & 0.5371 & 330.4 & 0.1652 \\

ARTS
& \textbf{0.8497} & \textbf{0.3927} & 250.6 & 0.1253 \\

\bottomrule
\end{tabular*}
\end{table}

ARTS achieves the highest mean triplet accuracy (0.8497) and the lowest mean normalized Robinson--Foulds
(RF) distance (0.3927) among the methods evaluated. Among the supervised approaches, ARTS
substantially outperforms AMbeRland-XGB, which achieves 0.7496 and 0.5371 on these two
metrics, respectively. Compared with instance-wise reconstruction methods, ARTS also
outperforms Cassiopeia-Greedy (0.7331 and 0.5405) and achieves comparable triplet accuracy
to LAML (0.8460) and Startle (0.8457), while yielding lower normalized RF distance than both
(0.4161 and 0.4334, respectively). ARTS reconstructs 34 lineages exactly,
compared with 11 for AMbeRland-XGB, 9 for Cassiopeia-Greedy, 33 for LAML and 23 for Startle.
A further advantage of ARTS over Startle and LAML is its reconstruction speed.
Reconstructing the full test set takes 251~s for ARTS (0.13~s per lineage), compared with
2,215~s for Startle and 116,754~s for LAML, corresponding to approximately 9-fold and
466-fold speedups, respectively. These results show that, once trained, ARTS combines strong
reconstruction quality with substantially lower reconstruction time than the two
instance-wise optimization methods.

\FloatBarrier
\section{Discussion}\label{sec5}
In particle physics, reconstructing a hidden tree from its leaves has often been formulated
as predicting a matrix of pairwise ancestral relations. We formulated the task as sequence
generation and compared ARTS with pairwise models using the same input features and data
splits. On the synthetic decay benchmark and on fully simulated BESIII events, ARTS exceeds
the two LCAG-based baselines by wider margins as the input-count threshold increases.
On the synthetic benchmark, the advantage persists across an eightfold range of training data. Two features of the
formulation plausibly contribute. The topology sequence grows linearly with the number of
participating leaves. A valid sequence specifies a tree directly, avoiding the need to
reconcile mutually inconsistent pairwise decisions. Autoregressive generation also
conditions each token on the structure already emitted.

The ablations expose two requirements that we expect to apply to any sequence encoding of an
unordered structure. Output symbols must be anchored to inputs: without positional identity,
the decoder cannot resolve which object an index token denotes, and accuracy falls to 77.11\%
even for trees with up to three leaves. And supervision should target the equivalence class
of a tree rather than one arbitrary serialization: with a matched training budget,
resampling sibling orders recovers 6.39 percentage points on the full test set, with the gain
concentrated where the number of equivalent serializations grows combinatorially.
Deterministic mass ordering adds a smaller, complementary benefit by removing nuisance
variation across events. The decoder's cross-attention is consistent with it having
internalized the nesting, following a stack-like discipline in which parentheses open and
close groups of inputs, although we make no claim that an explicit stack is implemented.

At detector level, pairwise discriminative approaches require explicit treatment of
non-participating candidates. In contrast, ARTS directly generates the selected candidate
indices and their hierarchical organization. Candidates absent from the generated sequence
are implicitly excluded, integrating candidate selection and tree reconstruction without
explicit background labels. On events containing background candidates, ARTS retains 98\% of
signal candidates and rejects 91\% of background candidates on average. It reconstructs 56\%
of complete trees across the full test set. We further develop a learned whole-tree
confidence score that combines sequence confidence, serialization multiplicity and candidate
count to assess the reliability of reconstructed decay trees. This scoring strategy supports
high-purity event selection and, together with ARTS's higher reconstruction accuracy,
achieves a more favorable purity--absolute-efficiency trade-off than the baselines over a
broad operating range (Fig.~\ref{fig:efficiency_purity}).

The lineage experiment tests whether the formulation extends beyond particle physics.
Replacing only the input encoder and retraining on simulated lineages, ARTS achieves triplet
accuracy comparable to the parsimony method Startle and the likelihood method LAML, with
lower normalized RF distance than both, and clearly outperforms the supervised pairwise
baseline AMbeRland-XGB, mirroring the pattern observed for decays. A key practical
distinction between ARTS and the instance-wise optimization methods Startle and LAML lies in
their computational approaches. Startle and LAML optimize each lineage through topology
search, whereas ARTS learns to reconstruct trees during training and applies autoregressive
decoding to new lineages without repeating instance-wise topology optimization, reducing
reconstruction time by roughly one to three orders of magnitude under the reported execution
settings. Unlike Startle and LAML, which are provided with site-specific mutation-state
probabilities, ARTS learns the mapping from barcode observations to topology from labelled
examples without these probabilities as explicit inputs. The present study does not evaluate
larger-scale cell-lineage reconstruction, as this lies beyond the scope of our cross-domain
evaluation.

Overall, ARTS offers a general sequence-generation formulation for reconstructing latent
trees from leaf-level observations. Results on particle-decay and cell-lineage data show
that the same topology representation, autoregressive learning
objective and decoding constraints can be retained across distinct observation modalities,
with domain-specific information
incorporated through input encoding and training. By treating the tree itself as the output
to be generated, this formulation provides a common basis for reconstructing hidden
hierarchies across different scientific domains.

\section{Methods}\label{meth}
\subsection{Tree representation and sequence construction}\label{subsec2.1}

For an input set of \(N\) observed objects, let
\[
X=\{\mathbf{x}_1,\mathbf{x}_2,\ldots,\mathbf{x}_N\},
\]
where \(\mathbf{x}_i\) denotes the feature representation of the \(i\)-th
object. The leaves of the target tree correspond to all or a subset of the
input objects, whereas internal nodes represent latent entities that are not
directly observed.

We represent the resulting tree topology as a symbolic sequence of input
indices and grouping parentheses (Fig.~\ref{fig:method_overview}). The structural
symbol set is
\[
V=\{x_1,x_2,\ldots,x_{N_{\max}}, (, )\},
\]
where \(x_i\) denotes the index token associated with the \(i\)-th input object
and \(N_{\max}\) is the maximum supported number of inputs. Parentheses delimit
the children of an internal node, and nested groups encode the hierarchy of
the tree. A topology is represented as
\(y=(y_1,y_2,\ldots,y_T)\), where \(y_t\in V\) and \(T\) is the structural
sequence length. The decoding vocabulary additionally includes start-of-sequence,
end-of-sequence and padding tokens, which are excluded from \(y\) and \(T\).

For a leaf corresponding to input object \(i\), we define \(s(\mathcal{T}) = x_i\). For a
one-level tree with \(k\) leaf children indexed by \(i_1,i_2,\ldots,i_k\), the sequence
representation is \(s(\mathcal{T})=(x_{i_1}x_{i_2}\cdots x_{i_k})\). More generally, for an
internal node with direct child subtrees
\(\mathcal{T}_1,\mathcal{T}_2,\ldots,\mathcal{T}_k\), we have
\(s(\mathcal{T})=\bigl(s(\mathcal{T}_1)s(\mathcal{T}_2)\cdots s(\mathcal{T}_k)\bigr)\).
Recursively applying this definition yields a balanced-parenthesis sequence for any finite
rooted tree, and a valid sequence can be deterministically mapped back to its topology by
parsing the nested groups. The same sequence representation is used for both particle-decay
and cell-lineage reconstruction; dataset-specific input and tree definitions are given under
\textit{Datasets}.

We construct training targets from the ground-truth trees using the sequence representation
defined above. In this representation, the same tree can be serialized in multiple
equivalent ways: permuting the child subtrees of an internal node changes the token order
while preserving the underlying topology~\cite{vinyals2016order}. During training, we
generate equivalent targets by independently permuting the child subtrees of each internal
node in the ground-truth tree. This strategy is conceptually related to the \(\pi\)-SGD
permutation-sampling approximation to Janossy pooling~\cite{murphy2019janossypooling}; in
that setting, permutations are applied to the input set, whereas here they are applied to
child subtrees in the output representation.

Let \(n\leq N\) denote the number of input objects participating as leaves in
the target tree, and let \(m\) denote the number of internal nodes. The
sequence contains \(n\) index symbols and one pair of parentheses for each
internal node, giving \(T=n+2m\). In the tree representation used here, each internal
node has at least two children, so \(m\leq n-1\) and \(T\leq 3n-2\).
The sequence length therefore scales linearly with the number of participating leaves while
preserving the complete tree topology. By comparison, LCAG-based particle-decay
reconstruction~\cite{bib32} requires \(O(N^2)\) pairwise output labels over the input set.
Here, \(n=N\) for the synthetic and cell-lineage benchmarks, whereas
\(n\leq N\) in the BESIII setting because additional background candidates may be present.

With this representation, tree reconstruction becomes a conditional
sequence-generation problem. Given the input-object features \(X\), ARTS
generates a structural sequence \(y\) representing the target tree. Its
conditional probability is factorized autoregressively as
\[
p_{\theta}(y\mid X)
=
\prod_{t=1}^{T}
p_{\theta}(y_t\mid y_{<t},X),
\qquad y_t\in V,
\]
where \(y_{<t}=(y_1,\ldots,y_{t-1})\) is the sequence prefix before step \(t\),
and \(\theta\) denotes the model parameters. Each token is predicted from
the input features and the preceding structural tokens.

\subsection{Model architecture}\label{subsec2.2}

ARTS implements the topology-sequence formulation with a Transformer
encoder--decoder architecture~\cite{bib19}
(Fig.~\ref{fig:method_overview}). The encoder applies
self-attention to contextualize the embedded input objects. The decoder
uses causal self-attention over the generated sequence prefix and
cross-attention to the encoder representations, followed by a projection
over the output vocabulary. All three experimental settings use five
encoder layers, six decoder layers, eight attention heads, an embedding
dimension of 512, a feed-forward hidden dimension of 2,048 and a dropout
rate of 0.3. The input-embedding modules used for the different observation
types are described below.

The two particle-decay settings use different input-embedding modules. For the synthetic
benchmark, each input object is a truth-level final-state particle represented only by its
four-momentum \((E,p_x,p_y,p_z)\), which is mapped to the model embedding dimension through
a linear projection. For the fully simulated BESIII Monte Carlo events, each reconstructed
particle candidate is represented by a 22-dimensional heterogeneous feature vector. To
accommodate the different feature availability of charged and neutral candidates, we use a
two-branch input-embedding module. The charged branch processes kinematic features,
electromagnetic-calorimeter (EMC) responses, track-geometry parameters and uncertainties,
and particle-identification (PID) information. Each feature group is encoded by a separate
multilayer perceptron (MLP), after which the resulting representations are concatenated and
mapped to the model embedding dimension through a fusion layer. The neutral branch uses only
kinematic and EMC features. Missing EMC information for charged candidates is represented by
a learnable placeholder embedding. Apart from their input-embedding modules, the two
settings use the same Transformer backbone and topology-sequence decoder.

The kinematic, EMC-response, track-geometry and PID modules use two-layer
MLPs with hidden dimensions of 32, 32, 64 and 32, respectively. The charged
and neutral branches concatenate their available group representations and
map them to the 512-dimensional embedding space through a two-layer fusion
MLP.

For cell-lineage data, we first construct a local representation for each cell
from its barcode states and then contextualize these representations using
pairwise mutation relationships between cells. Each site
state is treated as a categorical observation and combined with a learned site embedding and
an observation indicator. The resulting site-level features are pooled over observed sites
using learned attention weights to obtain a cell representation, while the fraction of
missing
sites is retained as an additional feature. State and site embeddings have
32 dimensions, and pairwise relation representations have 64 dimensions.

Pairwise cell relationships are encoded from five site-level categories:
both unedited, the same edit, conflicting edits, one edited and one unedited,
and missing in either cell. These features are pooled across sites to obtain a
base relation representation \(r_{ij}^{\mathrm{base}}\). A refinement branch
then uses the paired cell states, site identity, and state frequencies within the same
lineage to predict a residual correction \(\Delta r_{ij}\). The final
relation representation is
\[
r_{ij} = r_{ij}^{\mathrm{base}} + g\,\Delta r_{ij},
\]
where \(g\) is a learned scalar initialized to zero. The resulting relation representation
is incorporated into the cell--cell attention score as an additive bias,
\[
a_{ij} =
\frac{\mathbf{q}_i^{\top}\mathbf{k}_j}{\sqrt{d_a}} + b(r_{ij}),
\]
where \(\mathbf{q}_i\) and \(\mathbf{k}_j\) are query and key vectors of
dimension \(d_a\), and \(b(r_{ij})\) is a learned scalar derived from the
relation between cells \(i\) and \(j\). The contextualized cell representations are then passed to the
shared Transformer encoder and decoder, while the topology sequence,
autoregressive objective, and equivalent-sequence resampling mechanism are
retained.

We add a learnable positional embedding to each input-object representation
to identify its position \(i\), matching the output index token \(x_i\).

For particle-decay inputs, we apply mass-based ordering before adding
positional embeddings. For cell-lineage inputs, we retain the randomly
permuted barcode-matrix row order.

\subsection{Datasets}\label{sec3}
For particle-decay reconstruction, we use a synthetic benchmark generated with the
PhaseSpace library~\cite{bib38,bib39} and reconstructed particle candidates from fully
simulated BESIII Monte Carlo events. The synthetic benchmark provides truth-level
four-momenta \((E,p_x,p_y,p_z)\) for the final-state particles of each generated decay
topology. To recover the child subtrees of a group of leaves, we connect pairs whose
LCAG value is below the maximum for that group. We apply the same rule recursively
to each connected component until only individual leaves remain, then serialize
the resulting tree as described in Section~\ref{subsec2.1}. We use this benchmark to study the effect of training-set
size. For this study, we fix the number of topologies at 200 and use 2,000, 4,000, 8,000, or
16,000 training events per topology. All four settings share the same validation and test
sets, each containing 2,000 events for each of the 200 topologies.

For the BESIII setting, we use reconstructed particle candidates from fully simulated Monte
Carlo events. The sample is generated with the standard BESIII simulation chain. We simulate
\(e^+e^- \to \psi(2S)\) events, with the \(\psi(2S)\) subsequently decaying through the
cascade \(\psi(2S) \to \gamma\eta_c(2S)\), \(\eta_c(2S) \to \gamma h_c\), and \(h_c \to
\gamma\eta_c\), followed by \(\eta_c\) decays. Decay modes with measured branching fractions
are generated with EvtGen using values reported by the Particle Data
Group~\cite{PDG,EVTGEN}, whereas the remaining modes are modelled with
LundCharm~\cite{LUNDCHARM}. The detector response is simulated using the Geant4-based BESIII
detector simulation~\cite{GEANT4}. Charged tracks are reconstructed from the simulated
detector response, and particle-candidate hypotheses are formed according to PID
probabilities and the corresponding selection criteria. Because these criteria are not
mutually exclusive, a single charged track may produce multiple hypotheses, which are
treated as distinct input candidates. Neutral candidates are reconstructed primarily from
electromagnetic-calorimeter (EMC) responses. Truth matching labels candidates associated
with truth-level final-state particles in the target decay tree as signal candidates; all
remaining candidates are treated as background. By construction, every truth-level
final-state particle in the target tree is represented by at least one signal candidate. The
task is therefore to select the candidates belonging to the target decay and reconstruct
their complete hierarchical topology from the full candidate set.

We apply additional selection requirements to the reconstructed Monte Carlo sample. Events
are required to satisfy \(\chi^2<100\) for the kinematic fit and
\(\left|(m_{\mathrm{rec}}-m_{\mathrm{true}})/m_{\mathrm{true}}\right|<3\sigma\) for the
relative reconstructed-mass residual. Because the event counts across \(\eta_c\) decay trees
follow a long-tailed distribution, we retain the 200 most frequent complete decay-tree
categories, as defined by the TopoAna identifier \texttt{iDcyTr}, and perform stratified
sampling over these categories. The resulting sample contains 1,300,813 events, which are
split into training, validation, and test sets in an \(8{:}1{:}1\) ratio. For each
reconstructed particle candidate, we use 20 input variables grouped into charge and
particle-type information, four-momentum, EMC responses, track-geometry parameters and
uncertainties, and particle-identification probabilities. The angular variables \(\theta\)
and \(\phi\) are represented by their sine and cosine components to account for periodicity,
resulting in a 22-dimensional feature vector \(\mathbf{x}_i\in\mathbb{R}^{22}\).
Track-related features unavailable for neutral candidates are set to zero during
preprocessing. Detailed definitions of the input variables are provided in
Table~\ref{tab:besiii_inputs}.

For cell-lineage reconstruction, we generate lineage trees and barcode
matrices using Cassiopeia 2.1.0~\cite{bibCassiopeia}. Trees are simulated
under a pure-birth (Yule) process with exponentially distributed birth
waiting times of mean 1.0, stopping at 64 extant cells; no cell death or
fitness variation is modelled. Barcode evolution is then simulated along
each full tree at 20 editable sites, with one site per cassette and
10 possible edited states per site. Unedited sites mutate at a rate of
0.20 per unit branch time, and edited states are inherited without further
editing. Site-specific mutation-state probabilities are obtained by
normalizing independent exponential weights and are held fixed across
all lineages. Stochastic silencing is set to 0.15, with no heritable
silencing.

For each lineage, the number of observed cells is drawn uniformly from
the integers 8--40, and that many extant cells are sampled uniformly.
Their barcode states form the input character matrix, where 0 denotes
the unedited state, 1--10 the edited states and $-1$ a missing observation.
The reference tree is restricted to the sampled cells, with unary nodes
contracted and branch lengths excluded from the reconstruction target.
Matrix rows are randomly permuted before assigning leaf indices and
constructing the corresponding topology sequence.

The benchmark contains 500,000 training, 2,000 validation and 2,000 test
lineages, generated using separate random streams under the same simulation
parameters. The validation and test sets are fixed across methods and
training runs.

\subsection{Implementation}\label{sec3.2}
ARTS is implemented in PyTorch~\cite{bib41}. The particle-decay experiments
are performed on a server equipped with an NVIDIA A100 GPU, whereas the
cell-lineage experiments are performed on a separate server equipped with
Intel Xeon Gold 5220 CPUs and an NVIDIA TITAN RTX GPU. All ARTS models are trained using
AdamW~\cite{bib42} with cross-entropy loss
and an effective batch size of 256. The initial learning rate is \(1\times10^{-4}\) and is
reduced by a factor of
\(1/2\) based on the validation loss, down to a minimum of
\(1\times10^{-6}\).

The synthetic, BESIII, and cell-lineage models are trained for 50, 20, and
15 epochs, respectively.

For the particle-decay experiments, the number of equivalent target sequences
sampled per event is determined by the number of input objects \(N\):
\[
R(N)=
\begin{cases}
1, & N=2,\\
3, & 3 \leq N \leq 5,\\
5, & 6 \leq N \leq 8,\\
10, & 9 \leq N \leq 12,\\
30, & N>12.
\end{cases}
\]
Here, \(N\) denotes the number of final-state particles in the synthetic
benchmark and the total number of reconstructed particle candidates in the
BESIII sample. For cell-lineage reconstruction, each training lineage is
presented with 15, 30, or 60 equivalent target sequences per epoch for
8--16, 17--28, or 29--40 sampled cells, respectively.

During inference, we use beam search~\cite{bib37} with a beam width of 5 in
all three settings. Cell-lineage inference uses batches of 64 and a maximum
generation length of 120 tokens. We impose two index-level constraints
during decoding:
\begin{enumerate}
    \item \textbf{Range constraint}: index tokens $x_i$ with indices exceeding the number of
      input objects, namely $i > N$, are masked out.
    \item \textbf{Uniqueness constraint}: each $x_i$ is allowed to appear at most once in
      the same sequence, ensuring that no input object is assigned repeatedly.
\end{enumerate}

A single tree can correspond to multiple equivalent sequences, so the
cross-entropy loss measures the discrepancy between the model output and one
specified sequence label rather than the reconstructed topology itself. For
particle-decay validation, we therefore parse each model-generated sequence
back into an LCAG matrix and check whether it exactly matches the ground-truth
LCAG matrix. Specifically, we select the best-performing model using the exact
LCAG reconstruction accuracy defined below. For cell-lineage
data, checkpoint selection is based primarily on validation triplet accuracy.

\subsection{Evaluation metrics}\label{sec3.3}

For particle-decay reconstruction, we evaluate exact topology
accuracy using the LCAG representation~\cite{bib32}.
\begin{equation}
\mathrm{Acc}_{\mathrm{LCAG}}
=
\frac{1}{|\mathcal{D}|}
\sum_{i\in\mathcal{D}}Y_i,
\label{eq:acc_lcag}
\end{equation}
where \(\mathcal{D}\) is the evaluation set and
\(Y_i=\mathbf{1}[\hat{M}_i=M_i]\) indicates whether the predicted
LCAG matrix \(\hat{M}_i\) exactly matches the ground-truth matrix
\(M_i\) for event \(i\). For ARTS, the generated topology sequence
is parsed into a tree and converted to the corresponding LCAG
matrix. In the BESIII setting, both matrices include all input
candidates, with zero entries for pairs involving a
non-participating candidate.

In the BESIII setting, we additionally evaluate exact selection
accuracy, signal-candidate recall, and background rejection. For each event \(i\), let
\(C_i\) denote the input candidate set, \(S_i\subseteq C_i\) the
ground-truth signal-candidate set, and \(\hat{S}_i\subseteq C_i\) the
predicted set. For ARTS, \(\hat{S}_i\) contains the candidate indices
appearing in the generated sequence. Let \(B_i=C_i\setminus S_i\)
denote the background-candidate set and
\(\mathcal{D}'=\{i\in\mathcal{D}\mid |B_i|>0\}\) the subset of events
containing background candidates.

\medskip\noindent\textbf{Exact selection accuracy.}
The fraction of events for which the predicted candidate set exactly
matches the ground-truth signal-candidate set is
\begin{equation}
\mathrm{Acc}_{\mathrm{sel}}
=
\frac{1}{|\mathcal{D}|}
\sum_{i\in\mathcal{D}}
\mathbf{1}\left[\hat{S}_i=S_i\right].
\label{eq:acc_sel}
\end{equation}

\noindent\textbf{Recall.}
The event-averaged fraction of signal candidates retained in events
containing background candidates is
\begin{equation}
\mathrm{Rec}
=
\frac{1}{|\mathcal{D}'|}
\sum_{i\in\mathcal{D}'}
\frac{|\hat{S}_i\cap S_i|}{|S_i|}.
\label{eq:rec}
\end{equation}

\noindent\textbf{Background rejection rate.}
The event-averaged fraction of background candidates rejected in the
same event subset is
\begin{equation}
\mathrm{Rej}
=
\frac{1}{|\mathcal{D}'|}
\sum_{i\in\mathcal{D}'}
\frac{|B_i\setminus\hat{S}_i|}{|B_i|}.
\label{eq:rej}
\end{equation}

For cell-lineage reconstruction, we compare each predicted lineage tree with its
corresponding ground-truth tree using triplet accuracy and normalized RF distance.

\noindent\textbf{Triplet accuracy.}
Triplet accuracy measures the fraction of three-cell subsets for which
the predicted tree identifies the same closest-related pair as the
reference tree~\cite{bibCassiopeia}. We evaluate all triplets and count
unresolved predicted triplets as incorrect. Higher values indicate
better reconstruction.

\noindent\textbf{Normalized RF distance.}
For rooted trees, normalized RF distance is the number of nontrivial clades
found in only one tree, divided by the sum of the clade counts in both
trees~\cite{bibRF}. Singleton leaves and the full leaf set are excluded;
lower values indicate better agreement.

Both metrics are computed per lineage and averaged with equal weight across
the test set. Invalid predicted trees receive triplet accuracy 0 and normalized
RF distance 1 and remain in the averages. Exact reconstruction requires
matching labelled leaf sets and nontrivial clade sets, irrespective of branch
lengths. Cell-lineage reconstruction time is measured from input barcode
matrices to parsed prediction trees, excluding dataset and model
loading, metric computation and final output writing. Per-lineage
times are amortized over the full test set.

\subsection{Reconstruction confidence estimation}\label{subsec:confidence_methods}
For an event \(X\), let \(s\) denote the sequence generated by ARTS
and \(\widehat T\) the corresponding reconstructed tree. Let \(p_t\) be the selected-token
probability conditional on \(X\) and the preceding tokens, after the original decoding
constraints have been applied and probabilities renormalized. Unlike the structural sequence
length \(T\), which counts only index and parenthesis tokens, the scored length \(L\) also
includes the end-of-sequence token but excludes the start token and subsequent padding.
Using natural logarithms,
we define
\begin{equation}
c_{\mathrm{seq}} =
\exp\!\left(\frac{1}{L}\sum_{t=1}^{L}\log p_t\right),
\qquad
S_{\mathrm{count}} =
\sum_{t=1}^{L}\log p_t+
\sum_{v\in V_{\mathrm{int}}(\widehat T)}\log(k_v!),
\label{eq:confidence_scores}
\end{equation}
where \(V_{\mathrm{int}}(\widehat T)\) contains the internal nodes and
\(k_v\) is the number of children of node \(v\). For uniquely indexed leaves,
the product of \(k_v!\) over internal nodes counts the equivalent sibling
orderings. This correction is computed from the predicted tree without
evaluating alternative sequences; \(S_{\mathrm{count}}\) is a log-score
feature, not an exact tree probability.

We combine these scores with the total input-candidate count \(N\), and introduce two
interaction terms to account for candidate multiplicity:
\begin{equation}
\mathbf z=(N,c_{\mathrm{seq}},Nc_{\mathrm{seq}},S_{\mathrm{count}},NS_{\mathrm{count}})^\top,
\end{equation}
\begin{equation}
q(X)=\sigma\left(b+\mathbf w^\top\widetilde{\mathbf z}(X)\right).
\label{eq:confidence_model}
\end{equation}
For event \(i\), we write \(q_i=q(X_i)\), where \(X_i\) denotes its input
candidate set.
Here, $\widetilde{\mathbf z}$ denotes the standardized feature vector,
and $\sigma$ is the logistic sigmoid function. For rare invalid
generated trees, $S_{\mathrm{count}}$ and $NS_{\mathrm{count}}$
cannot be computed; these missing values are handled by training-set
median imputation and missing-value indicators.
We fit $b$ and $\mathbf w$ in Eq.~\ref{eq:confidence_model}
using $L_2$-regularized logistic regression.
The binary target is the same event-level correctness indicator
\(Y_i\) defined in Eq.~\ref{eq:acc_lcag}. Invalid predictions
are assigned \(Y_i=0\) and retained in the evaluation.
The resulting score \(q\) estimates the probability of complete
reconstruction correctness conditional on the input confidence
features.

The ARTS confidence estimator was developed using 10,000 events from the validation split
with five-fold cross-validation. The final estimator was then refitted on all 10,000 events
and applied to the BESIII test sample of 130,082 events. The reconstruction model and its
predictions remained fixed throughout. For BaumBauen and PASCL, \(c_{\mathrm{LCAG}}\) is
defined as the geometric mean of the probabilities assigned to the predicted LCAG classes
over all unique pairs of real candidates, using only the upper-triangular entries (\(i<j\))
of the LCAG matrix. Background class \(0\) is included, whereas padding is excluded. This
score is used directly in Fig.~\ref{fig:efficiency_purity}.

For Fig.~\ref{fig:efficiency_purity}, the event-level confidence score \(c_i\) is \(q_i\)
for ARTS and \(c_{\mathrm{LCAG},i}\) for the baselines. Events with \(c_i\geq\tau\) are
accepted, yielding
\begin{equation}
P_{\mathrm{rec}}(\tau)=
\frac{\sum_{i\in A_\tau}Y_i}{|A_\tau|},
\qquad
\epsilon_{\mathrm{abs}}(\tau)=
\frac{\sum_{i\in A_\tau}Y_i}{N_{\mathrm{evt}}},
\label{eq:confidence_selection}
\end{equation}
where \(A_\tau=\{i:c_i\geq\tau\}\), \(Y_i\) indicates complete reconstruction correctness
for the corresponding method, and \(N_{\mathrm{evt}}\) is the total number of evaluated
events. For each target purity, we report the maximum absolute efficiency
achieved on the test curve among thresholds satisfying the purity requirement and accepting at least 100 events.

\subsection{Baselines}\label{sec3.4}
For particle-decay reconstruction, we compare ARTS with two LCAG-based baselines, BaumBauen~\cite{bib32}
and PASCL~\cite{bib33}. BaumBauen uses an NRI-based architecture~\cite{bib40} to reconstruct
decay-tree structures by
predicting pairwise LCAG labels for all pairs of input particles. PASCL
uses the same LCAG representation and an NRI-based backbone, while introducing
graph-structured perturbation augmentation and supervised contrastive learning.

For the default synthetic benchmark with 200 topologies and 2,000 training
events per topology, we tune several PASCL hyperparameters and use
\(\texttt{step\_size}=0.05\), a contrastive-loss weight of
\(\lambda=0.05\), \(\texttt{perturb\_ratio}=0.05\), and
\(\texttt{dim\_feedforward}=1024\). This configuration achieves higher
validation \(\mathrm{Acc}_{\mathrm{LCAG}}\) than the default configuration
in our experiments. The same hyperparameter configuration is used for all
larger training-size settings without scale-specific retuning. PASCL is
trained for 120 epochs, and the checkpoint with the highest validation
\(\mathrm{Acc}_{\mathrm{LCAG}}\) is retained.

For the BESIII experiments, the published BaumBauen and PASCL
implementations, which were originally configured for four-momentum inputs, are adapted to
the heterogeneous reconstructed-candidate features. Both baselines use the same
candidate-level input-embedding module as ARTS, followed by their original NRI-based
backbones. Their LCAG supervision is extended to all input candidates: an off-diagonal pair
involving at least one background candidate is assigned the non-participating label \(0\).
BaumBauen is trained for up to 120 epochs with early stopping, whereas PASCL is trained for
50 epochs. Apart from the input embedding module, extended LCAG target, and training
settings described above, the original baseline architectures are retained, and no
additional dataset-specific hyperparameter search is performed.

For cell-lineage reconstruction, we compare ARTS with
Cassiopeia-Greedy~\cite{bibCassiopeia}, Startle~\cite{bibStartle},
LAML~\cite{bibLAML}, and AMbeRland-XGB, an XGBoost-based adaptation of
AMbeRland-TR~\cite{bibAMbeRland}. Cassiopeia-Greedy recursively partitions cells using
mutations inferred to have occurred early in the lineage, providing a greedy approximation
to maximum-parsimony reconstruction. Startle uses nearest-neighbour interchange initialized
with a neighbour-joining tree to search for a parsimonious tree under the star-homoplasy
model. LAML performs maximum-likelihood inference using EM optimization under its mixed-type
missing-data model, with topology search enabled. AMbeRland-TR is a supervised method that
predicts cell-pair relationships at successive tree levels and reconstructs the lineage
hierarchically. To accommodate training on 500,000 simulated lineage trees, we replace its
original GBM learner with XGBoost while retaining the hierarchical pairwise reconstruction
framework. We refer to this adapted version as AMbeRland-XGB. For Startle and LAML, we
provide the site-specific mutation-state probabilities used by the simulator. These priors
are not provided as explicit inputs to ARTS, Cassiopeia-Greedy, or AMbeRland-XGB. We follow
the parameter settings reported in the original studies where applicable, with adaptations
to the present benchmark. Cassiopeia-Greedy uses the default missing-data classifier, with
mutationless edges collapsed after reconstruction. The level-specific XGBoost classifiers
are trained for 1,000 boosting rounds without internal five-fold cross-validation.

\section*{Acknowledgements}
\phantomsection\addcontentsline{toc}{section}{Acknowledgements}
We thank the BESIII Collaboration for providing the simulated data used in this study.

\renewcommand{\bibsection}{\section*{\refname}\phantomsection\addcontentsline{toc}{section}{\refname}}
\bibliographystyle{unsrtnat}
\bibliography{references}

\clearpage
\appendix
\input{appendix}
\end{document}

%% file: appendix.tex
\titleformat{\section}{\Large\bfseries}{Appendix~\thesection}{0.6em}{}
\counterwithin*{table}{section}
\renewcommand{\thetable}{\thesection\arabic{table}}
\renewcommand{\theHtable}{app.\thesection.\arabic{table}}

\section{BESIII inputs and preprocessing}\label{note:besiii}
The BESIII candidate input vector contains 22 entries, grouped into charge and
particle-type information, four-momentum, electromagnetic-calorimeter (EMC)
responses, track parameters and particle-identification probabilities.
Table~\ref{tab:besiii_inputs} lists the entries in the order
documented for the input tensor. The angular coordinates are represented
by their sine and cosine components.

\begingroup
\small
\setlength{\tabcolsep}{4pt}
\renewcommand{\arraystretch}{1.35}
\begin{longtable}{@{}p{0.22\linewidth}p{\dimexpr0.78\linewidth-2\tabcolsep\relax}@{}}
\caption{BESIII candidate-level input features. Track and PID features are used only by the
charged-candidate branch.}\label{tab:besiii_inputs}\\
\toprule
Variable & Description \\
\midrule
\endfirsthead
\multicolumn{2}{l}{\small\textbf{Table \thetable\ (continued)}}\\
\toprule
Variable & Description \\
\midrule
\endhead
\midrule
\multicolumn{2}{r}{\small Continued on the next page}\\
\endfoot
\bottomrule
\endlastfoot
$q_{\mathrm{ch}}$ & Candidate electric charge \\
$c_{\mathrm{pid}}$ & Candidate particle-type hypothesis code \\
$E$ & Reconstructed energy \\
$p_x$ & Reconstructed momentum, $x$ component \\
$p_y$ & Reconstructed momentum, $y$ component \\
$p_z$ & Reconstructed momentum, $z$ component \\
$E_{\mathrm{EMC}}$ & Energy deposited in the EMC \\
$\ell_{\mathrm{EMC}}$ & EMC lateral shower moment \\
$a_{20,\mathrm{EMC}}$ & EMC shower-shape moment \\
$\cos\theta$ & Cosine of the track polar angle \\
$\sin\theta$ & Sine of the track polar angle \\
$\cos\phi$ & Cosine of the track azimuthal angle \\
$\sin\phi$ & Sine of the track azimuthal angle \\
$d_0$ & Transverse impact parameter \\
$z_0$ & Longitudinal impact parameter \\
$\sigma_{d_0}$ & Uncertainty in the transverse impact parameter \\
$\sigma_{z_0}$ & Uncertainty in the longitudinal impact parameter \\
$P_{\mathrm e}$ & Electron-hypothesis PID probability \\
$P_{\mu}$ & Muon-hypothesis PID probability \\
$P_{\pi}$ & Pion-hypothesis PID probability \\
$P_{\mathrm K}$ & Kaon-hypothesis PID probability \\
$P_{\mathrm p}$ & Proton-hypothesis PID probability \\
\end{longtable}
\endgroup

Candidate features are standardized using training-set statistics, which are
applied unchanged to the validation and test sets, except for categorical and
trigonometric features. Missing or unavailable detector features are handled
by the corresponding input embedding modules as described in Section~\ref{subsec2.2}.